\documentclass{article}

\usepackage{microtype}
\usepackage{graphicx}
\usepackage{subcaption}
\usepackage{booktabs} 
\usepackage[dvipsnames]{xcolor}

\usepackage{hyperref}

\usepackage[preprint]{icml2026}

\usepackage{amsmath}
\usepackage{amssymb}
\usepackage{mathtools}
\usepackage{amsthm}
\usepackage{multirow}
\usepackage{multicol}
\usepackage{colortbl}
\usepackage{orcidlink}
\usepackage{capt-of}
\usepackage[capitalize,noabbrev]{cleveref}

\theoremstyle{plain}

\theoremstyle{definition}

\theoremstyle{remark}

\usepackage[textsize=tiny]{todonotes}

\icmltitlerunning{PrePrint}

\newcommand{\icmlteaserfigure}{%
  \begin{minipage}{\textwidth}
    \centering
    \includegraphics[width=0.9\linewidth]{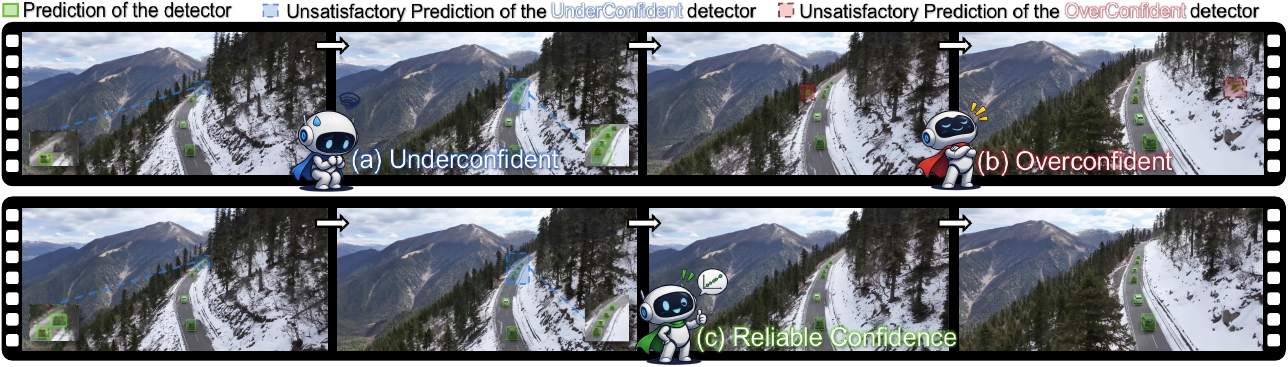}

    \captionof{figure}{
      Impact of reliable confidence on object detection and tracking in drone-following scenarios. The base YOLOv5m~\cite{YOLOv5}, trained on AI-TOD~\cite{ai-tod}, is directly applied to an unseen drone-captured video stream with SORT~\cite{SORT} for tracking. (a) and (b) show underconfident and overconfident predictions of the base detector, respectively, while (c) shows the post-trained detector from our Reliable Confidence Post-Training (RCPT). All three settings use the same confidence threshold of 0.25, demonstrating how RCPT retains valid detections while suppressing false positives to improve detection performance.
    }
    \label{fig:head}
  \end{minipage}%
}

\begin{document}

\twocolumn[
  \icmltitle{RCPT: Towards Reliable Confidence Post-Training in Object Detection}

  \icmlsetsymbol{equal}{*}
  \icmlsetsymbol{leader}{\ensuremath{\dagger}}

  \begin{icmlauthorlist}
      \icmlauthor{Xiaohan Zhang~\orcidlink{0000-0002-1420-1909}}{equal,leader,zju-ee}%
      \hspace{0.5em}
      \icmlauthor{Wangping Xu}{equal,poly}%
      \hspace{0.5em}
      \icmlauthor{Xiaokai Bai~\orcidlink{0009-0002-8382-2976}}{zju-ee}%
      \hspace{0.5em}
      \icmlauthor{Yiming Li \orcidlink{0009-0008-3212-1030}}{zju-ee}
      \icmlauthor{Si-Yuan Cao~\orcidlink{0000-0001-5143-4501}}{zju-nic,jinhua}%
      \hspace{0.5em}
      \icmlauthor{Xiaoxi Hu~\orcidlink{0000-0001-5702-1281}}{tsinghua}%
      \hspace{0.5em}
      \icmlauthor{Huang Xu}{raytron}%
      \hspace{0.5em}
      \icmlauthor{Hui-Liang Shen~\orcidlink{0000-0001-8469-019X}}{zju-ee}
    \end{icmlauthorlist}

  \icmlaffiliation{zju-nic}{
    Ningbo Global Innovation Center, Zhejiang University,
    Ningbo 315100, China
  }

  \icmlaffiliation{zju-ee}{
    College of Information Science and Electronic Engineering,
    Zhejiang University, Hangzhou 310027, China
  }

  \icmlaffiliation{poly}{
    Polytechnic Institute, Zhejiang University,
    Hangzhou 310015, China
  }

  \icmlaffiliation{jinhua}{
    Jinhua Institute of Zhejiang University,
    Jinhua 321000, China
  }

  \icmlaffiliation{tsinghua}{
    State Key Laboratory of Intelligent Green Vehicle and Mobility, Tsinghua University, Beijing 100084, China
  }

  \icmlaffiliation{raytron}{
      AI Research Institute, Raytron Microelectronics, China
    }

  \icmlcorrespondingauthor{Si-Yuan Cao}{cao\_siyuan@zju.edu.cn}

  \icmlkeywords{Machine Learning, Object Detection, Confidence Calibration}

  \vskip 0.3in

  \icmlteaserfigure

  \vskip 0.2in
  ]

\printAffiliationsAndNotice{
  \icmlEqualContribution
  \textsuperscript{\ensuremath{\dagger}} Project Leader.
  Emails of co-first authors:
  Xiaohan Zhang (zhangxh2023@zju.edu.cn);
  Wangping Xu (xuwping@zju.edu.cn).
}

\begin{abstract}
Confidence scores are fundamental to object detection. Improving confidence reliability therefore offers a general opportunity to enhance detection performance and benefit a wide range of applications. To this end, we propose Reliable Confidence Post-Training (RCPT), a general post-training framework that exploits diverse detection paths to provide complementary, path-specific supervision of prediction correctness. By optimizing confidence scores through proper scoring rules, RCPT improves both confidence reliability and the discrimination between correct and false detections. Extensive experiments across diverse detector architectures, modalities, and detection tasks demonstrate simultaneous improvements in confidence calibration and detection performance. These improvements also benefit downstream applications that rely on detection confidence. With modest additional training costs and no additional inference-time overhead, RCPT provides a readily transferable solution for improving detection across existing detection systems. The code is publicly available at \url{https://github.com/Temperature-ai/RCPT}.
\end{abstract}

\section{Introduction}
\label{sec:intro}

Object detection generates bounding boxes, class labels, and confidence scores for individual predictions. It has achieved remarkable progress over the past decade and has been widely applied in various applications, including robotics~\cite{shin2022environment,ye2023dynamic}, video surveillance~\cite{jha2021real,abba2024real}, and autonomous driving~\cite{RAG-Driver,safeauto}. 

Among a detector's outputs, confidence scores play an important role in practical detection systems~\cite{Shen_2022_CVPR, Liu_2024_TIP}. They are often used to determine which detections are retained for downstream processing. For example, autonomous driving systems apply confidence thresholds to detection outputs before tracking to suppress false positives (FPs) and prevent spurious object tracks~\cite{Luo_2021_ICCV}. The practical requirement makes reliable confidence estimates essential. 

However, improvements in detector architectures~\cite{YOLOv5,Faster-rcnn,DETR} and detection performance~\cite{YOLOV11,Cascade-rcnn,DNTR,FCOS} do not necessarily translate into reliable confidence estimates~\cite{10203655}. Conventional detection objectives primarily optimize detection performance, without explicitly ensuring that confidence scores reflect the actual probability of a detection being correct. In practice, we also observe substantial overlap between the confidence distributions of true-positive (TP) and false-positive (FP) detections, making it difficult to effectively suppress FPs through confidence thresholding while retaining TPs (Fig.~\ref{fig:head}(a) and Fig.~\ref{fig:head}(b)).

To improve confidence reliability, recent studies have introduced calibration methods~\cite{BPC,CAL-DETR,TCD} for object detection. However, existing calibration approaches fail to achieve effective TP-FP discrimination~\cite{RaCL}. Moreover, their auxiliary calibration objectives compromise the original detection performance, revealing a trade-off between confidence calibration and detection accuracy~\cite{BPC, TCD}.

These limitations suggest that confidence learning should be an integral part of object detection, rather than an isolated calibration objective. Its value lies in enabling more effective detection by retaining correct predictions and suppressing FPs, thereby improving detection and downstream performance. Moreover, confidence is an intrinsic component of object detection across architectures~\cite{YOLO26,YOLOv5,Faster-rcnn,DETR} and application domains~\cite{safeauto,bytetrack,EFLNet}, making its reliability a foundational concern shared by diverse detection systems. Addressing this problem therefore calls for general confidence-learning mechanisms that transcend individual detector architectures and detection tasks, with the potential to benefit a broad range of detection systems and their downstream applications.

To address this challenge, we develop a general post-training framework for reliable confidence learning in object detection, named Reliable Confidence Post-Training (RCPT). The key insight of RCPT is to exploit diverse detection paths to obtain complementary, context-dependent TP/FP supervision. By independently labeling each path and optimizing native confidence scores against these outcomes using proper scoring rules, RCPT learns more reliable and discriminative confidence estimates. Extensive experiments demonstrate that RCPT simultaneously improves confidence calibration, TP-FP discrimination, and detection performance, outperforming representative confidence calibration approaches. It further generalizes across diverse detector architectures, modalities, and detection tasks, with improved confidence translating into gains in downstream applications (Fig.~\ref{fig:head}(c)) such as multi-object tracking. Moreover, RCPT incurs modest additional training costs and can be readily applied to existing detectors without modifying their architectures or introducing additional inference-time overhead. Our Contributions are summarized as 

\begin{itemize}
    \item We establish reliable confidence learning as a fundamental problem in object detection, going beyond probability calibration to jointly address confidence reliability, TP-FP discrimination, and detection performance.

    \item We propose Reliable Confidence Post-Training (RCPT), a general post-training framework that exploits diverse detection paths and path-specific TP/FP supervision to improve native confidence estimates through proper scoring rules, without modifying detector architectures or inference procedures.

    \item Extensive experiments across diverse detector architectures, modalities, and tasks demonstrate that RCPT improves confidence calibration, TP-FP discrimination, and detection performance over representative calibration methods, with benefits extending to confidence-dependent downstream applications. RCPT also incurs modest training costs and introduces no additional inference-time overhead.
\end{itemize}

\section{Related Work}
\label{sec:Related_Work}

\paragraph{Object Detection} has traditionally followed two main paradigms, \emph{i.e.}, two-stage detectors~\cite{Faster-rcnn}, and one-stage detectors~\cite{YOLOv5,FCOS}. More recently, DETR~\cite{DETR} introduced the end-to-end detection paradigm, inspiring developments in such detection architectures~\cite{Deformable_Detr,DNTR}. Beyond architectural advances, extensive efforts have tailored object detectors to diverse tasks. Nevertheless, these developments primarily focus on localization and recognition performance, while the reliability of detection confidence scores remains comparatively underexplored.

\paragraph{Confidence Calibration in Object Detection} aims to align predicted confidence scores with the actual likelihood of prediction correctness. Existing calibration methods can be broadly divided into post-hoc and train-time approaches. Post-hoc methods~\cite{Guo2017Calibration, Platt1999Probabilistic, Zadrozny2002} adjust confidence scores after model training. In contrast, train-time methods~\cite{BPC, TCD, RaCL, Hebbalaguppe2022MDCA} incorporate calibration objectives into model optimization. Despite their advances, existing methods primarily focus on confidence calibration itself, with limited ability to jointly improve TP-FP discrimination and detection performance.

\section{Problem Definition}
\label{sec:problem_definition}

Existing confidence calibration aims to align predicted confidence scores with the conditional probability of prediction correctness. Let $F_\theta$ denote an object detector parameterized by $\theta$. For a detection sampled from its predictions under the standard evaluation protocol, let $S\in[0,1]$ denote its confidence score and $Y\in\{0,1\}$ its binary correctness label, where $Y=1$ indicates a true positive (TP) and $Y=0$ indicates a false positive (FP). Let $\mathcal{Q}_\theta$ denote the joint distribution of confidence scores and correctness labels induced by $F_\theta$. A perfectly calibrated detector satisfies:
\begin{equation}
    \mathbb{P}(Y=1\mid S=s)=s,
\end{equation}
where $s$ denotes a given confidence value. Probabilistic confidence estimation can be formulated using proper scoring rules:
\begin{equation}
    \mathcal{R}_{\mathrm{cal}}(F_\theta)
    =
    \mathbb{E}_{(S,Y)\sim\mathcal{Q}_\theta}
    \left[
    \ell_{\mathrm{proper}}(S,Y)
    \right],
\end{equation}
where $\ell_{\mathrm{proper}}$ denotes a proper scoring rule, such as the Brier score or negative log-likelihood (NLL), that penalizes inaccurate probability estimates.

However, probability calibration alone does not guarantee effective TP-FP discrimination~\cite{RaCL}. For example, assigning every prediction a constant confidence equal to the overall positive rate satisfies the calibration condition, yet provides no ability to distinguish correct from incorrect predictions. Moreover, strictly order-preserving post-hoc transformations~\cite{Guo2017Calibration,Platt1999Probabilistic,Zadrozny2002} cannot change ranking-based detection metrics such as average precision (AP). Although train-time calibration methods~\cite{BPC,TCD,RaCL,Hebbalaguppe2022MDCA} can modify detector parameters, their calibration objectives do not explicitly guarantee improved confidence discrimination or detection performance.

\paragraph{Reliable Confidence Learning.}
We formulate reliable confidence learning as a problem that jointly considers probabilistic reliability, TP-FP discrimination, and detection performance. Let $\mathcal{X}=\{x_n\}_{n=1}^{M}$ and $\mathcal{G}=\{G_n\}_{n=1}^{M}$ denote the evaluation images and their corresponding ground-truth annotations, respectively. The predictions produced by $F_\theta$ are denoted by $\mathcal{D}_\theta=\{F_\theta(x_n)\}_{n=1}^{M}$. We define three evaluation objectives:
\begin{equation}
\begin{aligned}
\mathcal{R}_{\mathrm{cal}}(F_\theta)
&=
\mathbb{E}_{(S,Y)\sim\mathcal{Q}_\theta}
[\ell_{\mathrm{proper}}(S,Y)],\\
\mathcal{R}_{\mathrm{disc}}(F_\theta)
&=
\mathbb{P}(S^+>S^-)
+\frac{1}{2}\mathbb{P}(S^+=S^-),\\
\mathcal{R}_{\mathrm{det}}(F_\theta)
&=
\operatorname{mAP}(\mathcal{D}_\theta,\mathcal{G}),
\end{aligned}
\end{equation}
where $S^+$ and $S^-$ are independently sampled confidence scores from TP and FP predictions, respectively. Thus, $\mathcal{R}_{\mathrm{disc}}$ measures the area under the receiver operating characteristic curve (AUROC), while $\operatorname{mAP}$ denotes mean average precision under the standard detection evaluation protocol. Our goal is to obtain a post-trained detector $F_{\theta'}$ whose native confidence scores simultaneously achieve:
\begin{equation}
\begin{aligned}
\mathcal{R}_{\mathrm{cal}}(F_{\theta'})
&< \mathcal{R}_{\mathrm{cal}}(F_\theta),\\
\mathcal{R}_{\mathrm{disc}}(F_{\theta'})
&> \mathcal{R}_{\mathrm{disc}}(F_\theta),\\
\mathcal{R}_{\mathrm{det}}(F_{\theta'})
&\geq \mathcal{R}_{\mathrm{det}}(F_\theta).
\end{aligned}
\label{eq:reliable_confidence_objective}
\end{equation}

Beyond improving confidence quality as an isolated objective, this formulation aims to make confidence scores more effective for detection ranking and threshold-based filtering, enabling better suppression of FPs while TPs. Since confidence scores also guide downstream processing, more reliable and discriminative estimates can provide stronger signals for subsequent decisions~\cite{Luo_2021_ICCV, bytetrack}. This establishes confidence learning as a means of improving both detection performance and the reliability of downstream applications.

\section{Method}
\label{sec:Method}

\subsection{Motivation}
Achieving our objectives in Eq.~\ref{eq:reliable_confidence_objective} (Sec.~\ref{sec:problem_definition}) requires three complementary properties. (1) \emph{Probabilistic supervision.} Confidence scores should reflect the actual probability of prediction correctness, requiring explicit correctness labels and proper scoring rules to learn reliable probability estimates. (2) \emph{Discriminative supervision.} Confidence calibration alone does not ensure that correct predictions receive higher confidence than incorrect ones. In object detection, prediction correctness is jointly determined by localization, classification, prediction competition, and matching~\cite{Faster-rcnn}. Therefore, supervision must capture informative TP-FP distinctions beyond a single fixed set of detection outcomes. (3) \emph{Direct confidence optimization}. Improved confidence estimates must be able to influence the detector's actual prediction ranking and selection. This requires optimizing the confidence scores within the detector itself, rather than merely applying post-hoc transformations that preserve prediction ordering and leave ranking-based detection performance unchanged.

\begin{figure*}[!htb]
  \centering
  \includegraphics[width=0.9\linewidth]{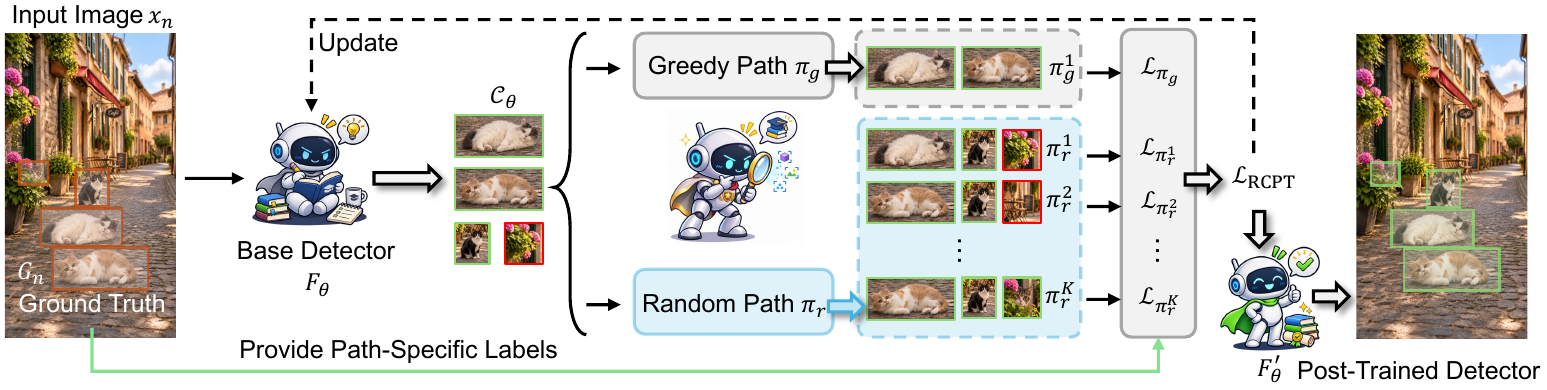}
    \caption{Overview of Reliable Confidence Post-Training (RCPT) framework. Given a pretrained detector, RCPT constructs greedy and sampled random detection paths from a shared candidate set, independently assigns path-specific TP/FP labels through ground-truth matching, and aggregates the resulting confidence losses for post-training. Notably, the pretrained detector's detection capabilities are preserved. Only confidence-prediction parameters are updated, while all other parameters remain frozen.}
   \label{fig:overview}
\end{figure*}

To meet these requirements, we design Reliable Confidence Post-Training (RCPT) framework with three complementary components. (1) \emph{Inference-aligned probabilistic supervision.} We retain the detector's standard greedy selection path and assign TP/FP labels to its resulting predictions, using these binary outcomes as probabilistic targets under proper scoring rules. (2) \emph{Diverse correctness supervision.} We introduce stochastic sampling of alternative detection paths, independently evaluating each path to obtain path-specific TP/FP labels. This exposes predictions to different selection outcomes and provides complementary correctness supervision beyond the standard greedy path. (3) \emph{Direct confidence optimization} rather than learning a separate calibration mapping, we use the correctness supervision collected from all paths to directly optimize the detector's original confidence scores. Consequently, the learned confidence improvements can directly influence detection ranking and filtering.

\subsection{Overview}
Fig.~\ref{fig:overview} illustrates the overall pipeline of RCPT. Given a training image $x_n$ and its ground-truth annotations $G_n$, the pretrained detector $F_\theta$ first generates a candidate set
\begin{equation}
    \mathcal{C}_\theta(x_n)
    =
    \{(b_{n,i},c_{n,i},s_{n,i})\}_{i=1}^{N_n},
\end{equation}
where $b_{n,i}$, $c_{n,i}$, and $s_{n,i}$ denote the bounding box, class prediction, and confidence score of candidate $i$, respectively. Based on this shared candidate set, RCPT constructs a collection of detection paths
\begin{equation}
    \Pi
    =
    \{\pi_g\}\cup\{\pi_r^k\}_{k=1}^{K},
\end{equation}
including the standard greedy path $\pi_g$ and $K$ sampled random paths $\pi_r^k$. Each path produces a selected prediction set $\mathcal{S}_\theta^\pi(x_n)\subseteq\mathcal{C}_\theta(x_n)$, which is independently matched against $G_n$ to obtain path-specific correctness labels $y_{n,i}^\pi\in\{0,1\}$. The corresponding confidence scores $s_{n,i}$ are then paired with these labels to compute path-specific proper scoring losses $\mathcal{L}_\pi$. These losses are aggregated across all paths to form the overall training objective $\mathcal{L}_{\mathrm{RCPT}}$, which updates the detector parameters from $\theta$ to $\theta'$, producing the post-trained detector $F_{\theta'}$. During inference, $F_{\theta'}$ retains the original greedy detection procedure without introducing additional inference-time operations.

\subsection{Reliable Confidence Post-Training (RCPT)}

1) \emph{Greedy and Random Paths.} Given $\mathcal{C}_\theta(x_n)$, the standard greedy path $\pi_g$ follows the detector's original confidence-based selection order. To obtain alternative detection outcomes, we additionally sample $K$ independent random paths without replacement. For each random path $k$, we initialize the remaining candidate set as $\mathcal{R}_1^{(k)}=\mathcal{C}_\theta(x_n)$. At each sampling step $t$, a candidate $i$ is selected from the remaining set $\mathcal{R}_t^{(k)}$ according to:

\begin{equation}
\begin{aligned}
q_{\tau,\epsilon}(i\mid\mathcal{R}_t^{(k)})
=&\ (1-\epsilon)
\frac{\exp(a_{n,i}/\tau)}
{\sum_{j\in\mathcal{R}_t^{(k)}}\exp(a_{n,j}/\tau)}
+\frac{\epsilon}{|\mathcal{R}_t^{(k)}|},
\end{aligned}
\end{equation}

where $a_{n,i}=\log(s_{n,i}(\theta)+\delta)$ denotes the confidence-derived sampling priority, $\tau>0$ controls sampling diversity, and $\epsilon\in[0,1]$ introduces uniform exploration. After selecting candidate $i_t^{(k)}$, it is removed from $\mathcal{R}_t^{(k)}$ before the next sampling step, i.e., $\mathcal{R}_{t+1}^{(k)}=\mathcal{R}_t^{(k)}\setminus\{i_t^{(k)}\}$. Repeating this process yields a complete candidate ordering $\pi_k=(i_1^{(k)},\ldots,i_{N_n}^{(k)})$, where $N_n=|\mathcal{C}_\theta(x_n)|$. Each sampled ordering is then processed by the detector's original selection operator $\mathcal{A}$ according to the corresponding candidate order, yielding:

\begin{equation}
    \mathcal{S}_\theta^\pi(x_n)
    =
    \mathcal{A}(\mathcal{C}_\theta(x_n),\pi),
    \quad
    \pi\in\Pi,
\end{equation}

where $\Pi=\{\pi_g,\pi_1,\ldots,\pi_K\}$ denotes the collection of greedy and sampled detection paths.

2) \emph{Path-specific Correctness Assignment.}
For each path $\pi$, its selected predictions are independently matched against $G_n$ using the standard one-to-one detection matching protocol. Let $\mathcal{M}_n^\pi$ denote the indices of matched predictions. The correctness label of each selected candidate is:
\begin{equation}
    y_{n,i}^{\pi}
    =
    \mathbb{I}(i\in\mathcal{M}_n^\pi),
    \qquad
    i\in\mathcal{S}_\theta^\pi(x_n).
\end{equation}
Thus, matched predictions are labeled as TP ($1$), while unmatched predictions are labeled as FP ($0$). Since matching is performed independently for each path, the same candidate can receive different correctness labels across detection paths.

3) \emph{Path-specific Confidence Loss.}
For each path-specific observation, we pair its correctness label with the corresponding native confidence score and calculate:
\begin{equation}
    \ell_{n,i}^{\pi}(\vartheta)
    =
    \ell_{\mathrm{proper}}
    \left(s_{n,i}(\vartheta),y_{n,i}^{\pi}\right).
\end{equation}
For example, using the Brier score:
\begin{equation}
    \ell_{\mathrm{Brier}}(s,y)=(s-y)^2.
\end{equation}

The greedy branch loss is calculated by averaging its selected prediction losses:
\begin{equation}
    \mathcal{L}_{g}
    =
    \frac{1}{|\mathcal{I}_g|}
    \sum_{(n,i)\in\mathcal{I}_g}
    \ell_{n,i}^{\pi_g}(\vartheta),
\end{equation}
where $\mathcal{I}_g$ denotes all greedy-path observations.

For the random branch, let $m_{n,i}$ denote the number of random paths selecting candidate $i$:
\begin{equation}
    m_{n,i}
    =
    \sum_{k=1}^{K}
    \mathbb{I}\left[
    i\in\mathcal{S}_\theta^{\pi_r^k}(x_n)
    \right].
\end{equation}
To prevent frequently selected candidates from dominating the supervision, we assign each observation an inverse-exposure weight:
\begin{equation}
\begin{aligned}
    \mathcal{L}_{r}
    =
    \frac{1}{|\mathcal{I}_r|}
    \sum_{(n,i)\in\mathcal{I}_r}
    \frac{1}{m_{n,i}}
    \sum_{k=1}^{K}
    \mathbb{I}\left[
    i\in\mathcal{S}_\theta^{\pi_r^k}(x_n)
    \right]
    \ell_{n,i}^{\pi_r^k}(\vartheta),
\end{aligned}
\end{equation}
where $\mathcal{I}_r$ contains candidates selected by at least one random path. This normalization ensures that each candidate has unit total exposure within the random branch.

4) \emph{Optimization.}
Finally, the greedy and random branch losses are combined to form the RCPT objective:
\begin{equation}
    \mathcal{L}_{\mathrm{RCPT}}
    =
    \lambda_g\mathcal{L}_g
    +
    \lambda_r\mathcal{L}_r,
    \qquad
    \lambda_g+\lambda_r=1,
\end{equation}
where $\lambda_g$ and $\lambda_r$ control the relative contibutions of the two branches. Starting from $\theta$, the detector parameters are updated by minimizing $\mathcal{L}_{\mathrm{RCPT}}$, yielding the post-trained parameters $\theta'$. All paths supervise the same native confidence scores, without introducing separate confidence predictors or explicit ranking losses. The resulting detector $F_{\theta'}$ retains the original inference procedure.

\section{Experiment}
\label{sec:Experiment}

\paragraph{Datasets.}
We evaluate RCPT on diverse benchmarks covering conventional object detection and a broad range of specialized detection tasks. For general object detection, we use COCO~\cite{COCO} and PASCAL VOC~\cite{VOC}, while AI-TOD~\cite{ai-tod} focuses on tiny object detection in aerial images. BDD100K~\cite{BDD100K} provides diverse autonomous driving scenes, and NEU-DET~\cite{NEUDET} represents industrial surface defect detection. To further evaluate the generality of RCPT across detection tasks and modalities, we include OV-COCO~\cite{COCO} for open-vocabulary detection, KAIST~\cite{KAIST} for multispectral pedestrian detection, TJ4DRadSet~\cite{TJ4DRadet} for 3D radar object detection, and SIRSTv2~\cite{SIRSTv2} for infrared small target detection. Together, these benchmarks cover diverse object categories, visual conditions, sensing modalities, and detection paradigms, providing a comprehensive evaluation of RCPT's applicability across detection scenarios.

\begin{table*}[!htb]
\centering
\caption{Comparison of post-hoc and train-time calibration
methods on YOLOv5~\cite{YOLOv5} On BDD100K~\cite{BDD100K} under the same image size. The best and second best results for each metric are highlighted in \textbf{bold} and \underline{underline}, respectively.}
\label{tab:calibration_comparison}
\setlength{\tabcolsep}{2pt}
\renewcommand{\arraystretch}{1.15}

\resizebox{\textwidth}{!}{
\begin{tabular}{llc|cc|cccc}
\toprule
Dataset & Calibration Type & Method
& mAP$_{50}$ $\uparrow$
& mAP$_{50:95}$ $\uparrow$
& Macro-ECE $\downarrow$
& Macro-AUROC $\uparrow$
& Pooled-ECE $\downarrow$
& Pooled-AUROC $\uparrow$ \\
\midrule

\multirow{8}{*}{BDD100K}
& Baseline & YOLOv5~\cite{YOLOv5}
& \underline{0.557} & \textbf{0.311} & 0.007 & 0.914 & 0.009 & 0.945 \\

& \multirow{3}{*}{Post-hoc}
& Temperature Scaling~\cite{Guo2017Calibration}
& \underline{0.557} & \textbf{0.311} & 0.006 & 0.913 & 0.010 & 0.946 \\
& & Platt Scaling~\cite{Platt1999Probabilistic}
& \underline{0.557} & \textbf{0.311} & 0.005 & 0.913 & 0.009 & 0.946 \\
& & Isotonic Regression~\cite{Zadrozny2002}
& \underline{0.557} & \textbf{0.311} & \textbf{0.001} & 0.903 & \textbf{0.001} & 0.946 \\

& \multirow{4}{*}{Train-time}
& MDCA~\cite{Hebbalaguppe2022MDCA}
& 0.552 & 0.306 & 0.007 & \underline{0.926} & 0.008 & 0.947 \\
& & TCD~\cite{Munir2022TCD}
& 0.551 & \underline{0.307} & 0.008 & 0.924 & 0.010 & 0.946 \\
& & BPC~\cite{Munir2023BPC}
& 0.536 & 0.296 & 0.006 & 0.931 & 0.006 & \underline{0.948} \\

& & Baseline + RCPT (Ours)
& \textbf{0.561} & \textbf{0.311} & \underline{0.003} & \textbf{0.934} & \underline{0.005} & \textbf{0.957} \\

\bottomrule
\end{tabular}
}
\end{table*}

\begin{table*}[!htb]
\centering
\caption{Comparison of baseline detectors and our method
across different detection architectures and datasets (COCO\cite{COCO}, VOC~\cite{VOC}, AI-TOD~\cite{ai-tod}, BDD100K~\cite{BDD100K}, and NEU-DET~\cite{NEUDET}). Each entry reports Baseline / Baseline + RCPT (Ours) under the same image size, with the better result highlighted in \textbf{bold}.}
\label{tab:main_results}
\setlength{\tabcolsep}{5pt}
\renewcommand{\arraystretch}{1.2}

\resizebox{\textwidth}{!}{
\begin{tabular}{lll|cc|cccc}
\toprule
Detector Type & Detector & Dataset
& mAP$_{50}$ $\uparrow$
& mAP$_{50:95}$ $\uparrow$
& Macro-ECE $\downarrow$
& Macro-AUROC $\uparrow$
& Pooled-ECE $\downarrow$
& Pooled-AUROC $\uparrow$ \\
\midrule

\multirow{5}{*}{\shortstack{One-stage\\Anchor-based}}
& \multirow{5}{*}{YOLOv5~\cite{YOLOv5}}
& COCO
& 0.638 / \textbf{0.644}
& 0.449 / \textbf{0.455}
& 0.007 / \textbf{0.005}
& 0.933 / \textbf{0.944}
& 0.007 / \textbf{0.005}
& 0.928 / \textbf{0.941} \\
& & VOC
& 0.855 / \textbf{0.859}
& 0.633 / \textbf{0.639}
& \textbf{0.016} / \textbf{0.016}
& 0.950 / \textbf{0.952}
& 0.016 / \textbf{0.016}
& 0.947 / \textbf{0.948} \\
& & AI-TOD
& 0.586 / \textbf{0.587} & 0.257 / \textbf{0.259} & 0.016 / \textbf{0.012} & 0.924 / \textbf{0.932} & 0.032 / \textbf{0.026} & 0.936 / \textbf{0.940} \\
& & BDD100K
& 0.557 / \textbf{0.561}
& \textbf{0.311} / \textbf{0.311}
& 0.007 / \textbf{0.003}
& 0.914 / \textbf{0.934}
& 0.009 / \textbf{0.005}
& 0.945 / \textbf{0.957} \\
& & NEU-DET
& 0.737 / \textbf{0.746}
& 0.428 / \textbf{0.433}
& 0.033 / \textbf{0.031}
& 0.882 / \textbf{0.888}
& \textbf{0.027} / \textbf{0.027}
& 0.889 / \textbf{0.897} \\

\midrule

\multirow{5}{*}{\shortstack{One-stage\\Anchor-free}}
& \multirow{5}{*}{YOLO26~\cite{YOLO26}}
& COCO
& 0.705 / \textbf{0.707} & \textbf{0.522} / \textbf{0.522} & 0.016 / \textbf{0.013} & 0.950 / \textbf{0.951} & 0.013 / \textbf{0.005} & \textbf{0.954} / \textbf{0.954} \\
& & VOC
& 0.862 / \textbf{0.863} & \textbf{0.663} / \textbf{0.663} & 0.030 / \textbf{0.027} & 0.960 / \textbf{0.961} & 0.020 / \textbf{0.019} & 0.963 / \textbf{0.964} \\
& & AI-TOD
& 0.659 / \textbf{0.660}
& 0.321 / \textbf{0.321}
& 0.038 / \textbf{0.022}
& 0.947 / \textbf{0.948}
& 0.075 / \textbf{0.029}
& \textbf{0.957} / \textbf{0.957}  \\
& & BDD100K
& 0.605 / \textbf{0.606} & \textbf{0.341} / \textbf{0.341} & 0.041 / \textbf{0.020} & \textbf{0.934} / \textbf{0.934} & 0.040 / \textbf{0.010} & 0.964 / \textbf{0.965} \\
& & NEU-DET
& 0.769 / \textbf{0.771}
& 0.443 / \textbf{0.446}
& 0.039 / \textbf{0.028}
& 0.941 / \textbf{0.941}
& 0.026 / \textbf{0.021}
& 0.945 / \textbf{0.946} \\

\midrule

\multirow{5}{*}{\shortstack{Two-stage\\Anchor-based}}
& \multirow{5}{*}{Faster R-CNN~\cite{Faster-rcnn}}
& COCO
& 0.590 / \textbf{0.591}
& 0.372 / \textbf{0.375}
& 0.056 / \textbf{0.013}
& \textbf{0.935} / \textbf{0.935}
& 0.063 / \textbf{0.013}
& 0.943 / \textbf{0.944} \\
& & VOC
& 0.766 / \textbf{0.774}
& 0.495 / \textbf{0.509}
& 0.033 / \textbf{0.004}
& \textbf{0.968} / \textbf{0.968}
& 0.036 / \textbf{0.003}
& 0.970 / \textbf{0.971} \\
& & AI-TOD
& 0.328 / \textbf{0.333}
& 0.129 / \textbf{0.131}
& 0.028 / \textbf{0.002}
& 0.957 / \textbf{0.962}
& 0.054 / \textbf{0.004}
& 0.970 / \textbf{0.973} \\
& & BDD100K
& 0.462 / \textbf{0.473}
& 0.226 / \textbf{0.237}
& 0.068 / \textbf{0.006}
& 0.896 / \textbf{0.905}
& 0.106 / \textbf{0.008}
& 0.928 / \textbf{0.933} \\
& & NEU-DET
& 0.734 / \textbf{0.748}
& 0.371 / \textbf{0.381}
& 0.030 / \textbf{0.011}
& \textbf{0.948} / \textbf{0.948}
& 0.031 / \textbf{0.010}
& \textbf{0.955} / \textbf{0.955} \\

\midrule

\multirow{5}{*}{\shortstack{End-to-end\\Query-based}}
& \multirow{5}{*}{Deformable DETR~\cite{Deformable_Detr}}
& COCO
& \textbf{0.637} / 0.636
& 0.445 / \textbf{0.446}
& 0.063 / \textbf{0.016}
& 0.877 / \textbf{0.883}
& 0.062 / \textbf{0.012}
& 0.897 / \textbf{0.904} \\
& & VOC
& 0.824 / \textbf{0.829}
& 0.610 / \textbf{0.615}
& 0.029 / \textbf{0.004}
& 0.924 / \textbf{0.943}
& 0.032 / \textbf{0.002}
& 0.926 / \textbf{0.947} \\
& & AI-TOD
& 0.178 / \textbf{0.182}
& 0.054 / \textbf{0.056}
& 0.059 / \textbf{0.010}
& 0.935 / \textbf{0.939}
& 0.070 / \textbf{0.010}
& 0.913 / \textbf{0.922} \\
& & BDD100K
& \textbf{0.574} / \textbf{0.574}
& 0.301 / \textbf{0.302}
& 0.082 / \textbf{0.009}
& 0.913 / \textbf{0.916}
& 0.081 / \textbf{0.011}
& 0.930 / \textbf{0.937} \\
& & NEU-DET
& \textbf{0.702} / \textbf{0.702}
& \textbf{0.408} / \textbf{0.408}
& 0.049 / \textbf{0.008}
& 0.823 / \textbf{0.825}
& 0.052 / \textbf{0.006}
& 0.816 / \textbf{0.825} \\



\bottomrule
\end{tabular}
}
\end{table*}

\begin{table*}[!htb]
\centering
\caption{Comparison of baseline detectors and our method across different 2D and 3D detection tasks.
Each entry reports Baseline / Baseline + RCPT (Ours)  under the same image size, with the better result highlighted in \textbf{bold}.}
\label{tab:main_results2}
\setlength{\tabcolsep}{1.5pt}
\renewcommand{\arraystretch}{1.08}
\scriptsize

\resizebox{\textwidth}{!}{
\begin{tabular}{lll|cc|cccc}
\toprule

\multicolumn{9}{l}{\textbf{\textit{2D Object Detection}}} \\
\cmidrule(lr){1-9}

Task & Detector & Dataset
& mAP$_{50}$ $\uparrow$
& mAP$_{50:95}$ $\uparrow$
& Macro-ECE $\downarrow$
& Macro-AUROC $\uparrow$
& Pooled-ECE $\downarrow$
& Pooled-AUROC $\uparrow$ \\
\midrule

\shortstack[l]{Open-Vocabulary Object Detection}
& YOLO-World~\cite{YOLOWorld}
& OV-COCO~\cite{COCO}
& 0.586 / \textbf{0.616}
& 0.433 / \textbf{0.450}
& 0.031 / \textbf{0.029}
& 0.841 / \textbf{0.879}
& \textbf{0.035} / \textbf{0.035}
& 0.862 / \textbf{0.905} \\

\shortstack[l]{Infrared Small Target Detection}
& EFLNet~\cite{EFLNet}
& SIRSTv2~\cite{SIRSTv2}
& \textbf{0.646} / \textbf{0.646}
& 0.217 / \textbf{0.221}
& 0.015 / \textbf{0.013}
& 0.983 / \textbf{0.984}
& 0.015 / \textbf{0.013}
& 0.983 / \textbf{0.984} \\

\shortstack[l]{Multispectral Object Detection}
& TFDet~\cite{TFDet}
& KAIST~\cite{KAIST}
& 0.822 / \textbf{0.838}
& 0.381 / \textbf{0.391}
& \textbf{0.002} / 0.003
& 0.937 / \textbf{0.951}
& \textbf{0.002} / 0.003
& 0.937 / \textbf{0.951} \\

\midrule

\multicolumn{9}{l}{\textbf{\textit{3D Object Detection}}} \\
\cmidrule(lr){1-9}

Task & Detector & Dataset
& mAP$_{\text{3D}}$ $\uparrow$
& mAP$_{\text{BEV}}$ $\uparrow$
& Macro-ECE $\downarrow$
& Macro-AUROC $\uparrow$
& Pooled-ECE $\downarrow$
& Pooled-AUROC $\uparrow$ \\
\midrule

\shortstack[l]{Radar-Camera Object Detection}
& R4Det~\cite{r4det}
& TJ4DRadSet~\cite{TJ4DRadet}
& 0.474 / \textbf{0.478}
& 0.544 / \textbf{0.545}
& 0.012 / \textbf{0.004}
& 0.935 / \textbf{0.947}
& 0.014 / \textbf{0.003}
& 0.941 / \textbf{0.957} \\

\bottomrule
\end{tabular}
}
\end{table*}

\paragraph{Evaluation Metrics.}
We evaluate RCPT using metrics covering detection performance, confidence quality, and downstream tracking. For 2D object detection, we report mAP$_{50}$ and mAP$_{50:95}$~\cite{Faster-rcnn}, while 3D detection is evaluated using 3D mAP and BEV mAP~\cite{SGDet3D}. Confidence quality is assessed using Expected Calibration Error (ECE) and the Area Under the Receiver Operating Characteristic Curve (AUROC), with both macro-averaged and pooled results reported. Macro metrics average per-class measurements, whereas pooled metrics are computed over all predictions jointly. For downstream tracking, we report Higher Order Tracking Accuracy (HOTA) and Multiple Object Tracking Accuracy (MOTA) for overall performance, Detection Accuracy (DetA) and Association Accuracy (AssA) for detection and association quality, respectively, and Identification F1 Score (IDF1) for identity consistency~\cite{bytetrack}.

\paragraph{Implementation Details.}
All experiments are conducted on a single NVIDIA RTX 3090 GPU. During post-training, only the confidence-related parameters are optimized, while all remaining detector parameters are kept frozen, resulting in modest training costs. As RCPT is evaluated across diverse detector architectures with different detection pipelines, architecture-specific implementation details and hyperparameter settings are provided in the \emph{Appendix}. Despite these implementation differences, the core RCPT formulation remains unchanged across all detectors, requiring only architecture-specific engineering adaptations.

\subsection{Comparison Results}

\paragraph{RCPT improves confidence while enhancing detection performance.}
Table~\ref{tab:calibration_comparison} compares RCPT with representative post-hoc~\cite{Guo2017Calibration, Platt1999Probabilistic, Zadrozny2002} and train-time calibration methods~\cite{BPC, TCD, Hebbalaguppe2022MDCA} on BDD100K~\cite{BDD100K} using YOLOv5~\cite{YOLOv5}. 

\textbf{(1)} \emph{Post-hoc calibration fails to improve TP-FP discrimination.} Although these methods reduce calibration errors, they provide no consistent improvement in AUROC, with macro-AUROC declining across all three methods. Meanwhile, detection performance remains unchanged, as post-hoc calibration does not improve the underlying detector.

\textbf{(2)} \emph{Train-time calibration compromises detection performance.} While these methods improve AUROC, their gains in confidence discrimination come with consistent reductions in mAP metrics, and calibration improvements are not uniform across methods. This highlights the challenge of improving confidence quality while preserving detection accuracy.

\begin{figure}[!htb]
  \centering
  \includegraphics[width=1.0\linewidth]{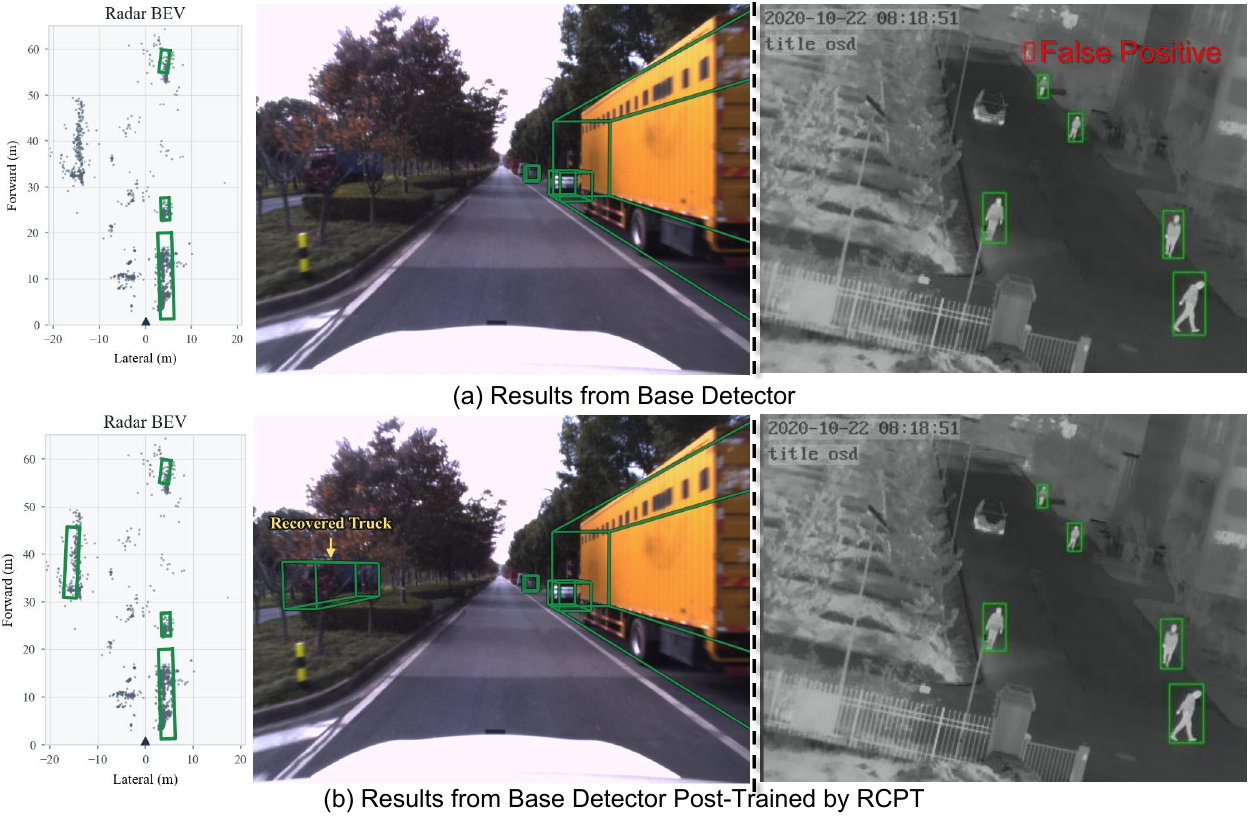}
    \caption{Qualitative comparison. (a) Base detector and (b) RCPT-post-trained detector predictions under the same confidence threshold. RCPT recovers missed objects while suppressing false positives. The results demonstrate general effectiveness of RCPT.}
   \label{fig:vis}
\end{figure}

\textbf{(3)} \emph{RCPT achieves simultaneous improvements across all three objectives.} It improves both macro and pooled confidence calibration, achieves the highest AUROC under both aggregation strategies, and improves mAP$_{50}$ while maintaining the best mAP$_{50:95}$. These results demonstrate that RCPT effectively translates confidence learning into improved detection performance, overcoming the limitations of existing calibration approaches.



\paragraph{Generalization across detector architectures and datasets.}
Table~\ref{tab:main_results} evaluates RCPT across four detector architectures and five diverse benchmarks. 

\textbf{(1)} \emph{RCPT generalizes across fundamentally different detection architectures.} Consistent improvements are observed across one-stage anchor-based~\cite{YOLOv5}, one-stage anchor-free~\cite{YOLO26}, two-stage~\cite{Faster-rcnn}, and end-to-end query-based~\cite{DETR} detectors. In particular, calibration errors decrease in nearly all settings, while AUROC consistently improves or remains unchanged, demonstrating that RCPT generalizes well across detector architectures.

\textbf{(2)} \emph{The improvements extend across diverse detection scenarios.} RCPT consistently benefits detectors evaluated on general object detection, aerial tiny object detection, autonomous driving, and industrial defect detection benchmarks. These results demonstrate that its effectiveness extends beyond individual datasets and detection scenarios.

\textbf{(3)} \emph{Improved confidence translates into better detection performance.} RCPT improves mAP$_{50}$ in most settings and consistently improves or preserves mAP$_{50:95}$ across all detector-dataset combinations. Together, these results demonstrate that RCPT achieves broad improvements in confidence quality while preserving or enhancing the underlying detection performance across diverse architectures and tasks.

\paragraph{Generality across detection tasks and modalities.}
Table~\ref{tab:main_results2} further evaluates RCPT across diverse 2D and 3D detection tasks. RCPT improves or preserves detection performance in all settings, including 3D mAP and BEV mAP. In particular, it improves detection accuracy in open-vocabulary, multispectral, and radar-camera 3D detection, while also improving localization performance in infrared small target detection. These results demonstrate that RCPT provides a general confidence-learning mechanism that enhances detection performance across diverse tasks and modalities while retaining a unified core formulation. The effectiveness can also be seen in examples of Fig.~\ref{fig:vis}.

\begin{table*}[!htb]
\centering
\caption{Downstream multi-object tracking performance using YOLOv5~\cite{YOLOv5} with different tracking association mechanisms on the validation set of BDD100K MOT~\cite{BDD100K}. We distinguish confidence-sensitive ByteTrack from the motion-dominant OC-SORT. Each entry reports Baseline / Baseline + RCPT (Ours)  under the same image size, with the better result highlighted in \textbf{bold}.}
\label{tab:downstream_tracking}
\setlength{\tabcolsep}{10pt}
\renewcommand{\arraystretch}{1.1}
\scriptsize
\resizebox{\textwidth}{!}{
\begin{tabular}{lcccccc}
\toprule
Detector & Tracker
& mHOTA $\uparrow$
& mMOTA $\uparrow$
& mDetA $\uparrow$
& mIDF1 $\uparrow$
& mAssA $\uparrow$ \\
\midrule

\multicolumn{7}{l}{\textit{Confidence-sensitive association}} \\
\addlinespace[2pt]

YOLOv5~\cite{YOLOv5} & ByteTrack (w.o. ReID)~\cite{bytetrack}
& 0.284 / \textbf{0.289}
& 0.237 / \textbf{0.242}
& 0.211 / \textbf{0.229}
& 0.341 / \textbf{0.348}
& \textbf{0.407} / 0.386 \\

YOLOv5~\cite{YOLOv5} & ByteTrack (w. ReID)~\cite{bytetrack}
& 0.108 / \textbf{0.118}
& 0.050 / \textbf{0.052}
& 0.090 / \textbf{0.108}
& 0.080 / \textbf{0.095}
& \textbf{0.140} / 0.138 \\

\midrule

\multicolumn{7}{l}{\textit{Motion-dominant association}} \\
\addlinespace[2pt]

YOLOv5~\cite{YOLOv5} & OC-SORT~\cite{OCSORT}
& \textbf{0.301} / \textbf{0.301}
& \textbf{0.233} / 0.230
& 0.238 / \textbf{0.239}
& \textbf{0.348} / \textbf{0.348}
& 0.396 / \textbf{0.397} \\

\bottomrule
\end{tabular}}
\end{table*}

\paragraph{Benefits for downstream task.}
Table~\ref{tab:downstream_tracking} evaluates whether improved detection confidence translates into better downstream multi-object tracking under different association mechanisms. 

\textbf{(1)} \emph{RCPT benefits confidence-sensitive tracking.} With ByteTrack~\cite{bytetrack}, RCPT consistently improves HOTA, MOTA, DetA, and IDF1 under both ReID settings. These gains demonstrate that improved detection confidence benefits both detection quality and identity estimation. ByteTrack~\cite{bytetrack} performs association in two stages based on high- and low-confidence detection groups. Changes in confidence scores can alter the composition and matching order of these groups, consequently affecting temporal association consistency measured by AssA. This effect is more pronounced without ReID, whereas appearance-based association largely maintains AssA when ReID is enabled. Nevertheless, the improvements in DetA translate into consistent gains in overall tracking performance across both configurations.

\textbf{(2)} \emph{The benefits extend beyond confidence-dependent association.} Even with motion-dominant OC-SORT~\cite{OCSORT}, which relies primarily on motion cues for data association, RCPT slightly improves both DetA and AssA while maintaining HOTA and IDF1. MOTA also remains comparable. These results demonstrate that RCPT can benefit downstream tracking under different association mechanisms, with particularly pronounced gains when detection confidence directly influences association decisions.


\subsection{Ablation Study}

\begin{table*}[!htb]
\centering
\caption{Ablation study on stochastic detection path
sampling using YOLOv5~\cite{YOLOv5} on AI-TOD~\cite{ai-tod}.}
\label{tab:ablation_path_sampling}
\setlength{\tabcolsep}{7pt}
\renewcommand{\arraystretch}{1.2}

\resizebox{\textwidth}{!}{
\begin{tabular}{lcc|cc|cccc}
\toprule
Variant
& Random Path
& Greedy Paths
& mAP$_{50}$ $\uparrow$
& mAP$_{50:95}$ $\uparrow$
& Macro-ECE $\downarrow$
& Macro-AUROC $\uparrow$
& Pooled-ECE $\downarrow$
& Pooled-AUROC $\uparrow$ \\
\midrule

Baseline
& $\times$ & $\times$
& 0.586 & 0.257 & 0.016 & 0.924 & 0.032 & 0.936 \\


Random-only
& $\checkmark$ & $\times$
& 0.586 & 0.255 & 0.016 & 0.926 & 0.029 & 0.938 \\
\midrule

Greedy + Random (Full RCPT)
& $\checkmark$ & $\checkmark$
& 0.587 & 0.259 & 0.012 & 0.932 & 0.026 & 0.940 \\

\bottomrule
\end{tabular}
}
\end{table*}

\begin{table*}[!htb]
\centering
\caption{Ablation study on path-specific TP/FP labeling
using YOLOv5~\cite{YOLOv5} on AI-TOD~\cite{ai-tod}.}
\label{tab:ablation_path_labeling}
\setlength{\tabcolsep}{3pt}
\renewcommand{\arraystretch}{1.2}

\resizebox{\textwidth}{!}{
\begin{tabular}{ll|cc|cccc}
\toprule
Variant
& TP/FP Label Assignment
& mAP$_{50}$ $\uparrow$
& mAP$_{50:95}$ $\uparrow$
& Macro-ECE $\downarrow$
& Macro-AUROC $\uparrow$
& Pooled-ECE $\downarrow$
& Pooled-AUROC $\uparrow$ \\
\midrule

Shared Labels
& Reuse Greedy-path labels across all paths
& 0.588 & 0.259 & 0.013 & 0.932 & 0.028 & 0.938 \\

Path-specific Labels (Full RCPT)
& Independently assign labels for each path
& 0.587 & 0.259 & 0.012 & 0.932 & 0.026 & 0.940 \\

\bottomrule
\end{tabular}
}
\end{table*}

\paragraph{Complementary contributions of greedy and random paths.}
Table~\ref{tab:ablation_path_sampling} investigates the contributions of different detection paths in RCPT. \textbf{(1)} \emph{Random paths provide complementary correctness supervision.} Compared with the baseline, Random-only improves both macro and pooled AUROC, while reducing pooled ECE. However, its detection performance remains largely unchanged, indicating that diverse correctness observations alone provide limited gains in detection ranking when the standard greedy path is excluded.

\textbf{(2)} \emph{Combining greedy and random paths enables consistent improvements .} Adding the greedy path to random-path supervision further improves confidence calibration and TP-FP discrimination, while also increasing both mAP metrics. The full RCPT achieves the best results across all metrics, demonstrating that the greedy path provides complementary inference-aligned supervision. Their combination allows RCPT to improve probabilistic reliability, prediction discrimination, and detection performance simultaneously.

\paragraph{Importance of path-specific correctness supervision.}
Table~\ref{tab:ablation_path_labeling} investigates the effect of independently assigning TP/FP labels to different detection paths. 

\textbf{(1)} \emph{Reusing greedy-path labels limits the effectiveness of multi-path supervision.} Although shared labels preserve detection performance, they cannot capture changes in prediction correctness across different detection paths, resulting in less informative confidence supervision.

\textbf{(2)} \emph{Path-specific labeling provides more informative correctness supervision.} Independently assigning TP/FP labels improves both macro and pooled calibration, while increasing pooled AUROC from 0.938 to 0.940. Macro-AUROC remains unchanged, and detection performance is essentially preserved. These results demonstrate that independently capturing path-dependent correctness outcomes provides more effective supervision for learning reliable confidence estimates without compromising detection performance.

\subsection{Discussion}
\paragraph{The practical potential of RCPT.}
Beyond improving detection performance, RCPT offers a practical approach to enhancing existing detection systems through reliable confidence learning. By improving confidence reliability without altering detector architectures or inference procedures, RCPT can be readily incorporated into existing detection pipelines as an additional post-training stage. Its applicability across diverse detection architectures and sensing modalities makes it particularly attractive for real-world systems, where reliable detection outputs are essential for downstream operations. The demonstrated benefits in multi-object tracking further highlight its potential to improve not only individual detectors but also the systems built upon them. More broadly, RCPT provides a computationally efficient way to enhance the reliability of existing perception systems without requiring architectural redesign or additional inference resources, offering a practical pathway toward more reliable object detection in applications.

\section{Conclusion}
\label{sec:Conclusion}

In this work, we introduced RCPT, a general post-training framework that improves object detection through confidence calibration. By jointly enhancing confidence reliability, TP-FP discrimination, and detection performance, RCPT establishes confidence learning as an effective means of advancing object detection. Its applicability across diverse detector architectures, tasks, and sensing modalities, together with its low training cost and zero additional inference-time overhead, makes it readily transferable to existing detection systems and practical applications. We hope RCPT provides a broadly applicable approach for improving detection systems across a wide range of real-world scenarios and encourages further exploration of reliable confidence learning in the object detection community.

\bibliography{Ref}
\bibliographystyle{icml2026}

\newpage
\appendix
\section*{Appendix}

\section{Additional Method Analysis}
\label{app:method_analysis}

\subsection{Motivation for Multi-Path Supervision}
\label{app:multi_path_motivation}

The correctness of a detection candidate depends not only on its localization and classification quality, but also on the selection of competing predictions and their subsequent matching with ground-truth objects. Consequently, the same candidate may receive different TP/FP labels under different detection paths due to changes in prediction selection and one-to-one matching. The standard greedy path provides correctness supervision aligned with the detector's actual inference procedure, but captures only one particular detection outcome. Alternative detection paths expose candidates to different selection and matching contexts, potentially revealing additional correctness information. Importantly, independently assigning TP/FP labels to each path preserves these path-dependent correctness variations, whereas reusing greedy-path labels would eliminate such complementary supervision. RCPT therefore combines two complementary sources of supervision, \emph{i.e.}, the greedy path anchors confidence learning to actual inference outcomes, while random paths provide additional correctness observations under alternative detection contexts. Both branches optimize the same native confidence scores, enabling the detector to exploit richer correctness supervision without introducing separate confidence predictors.

\subsection{Mathematical Interpretation of Inverse Exposure Weighting}
\label{app:inverse_exposure}

The inverse exposure weighting in Eq.~\ref{eq:14} has a useful candidate-level interpretation. For each candidate $(n,i)\in\mathcal I_r$, define its empirical correctness rate across the random paths selecting it as
\begin{equation}
    \bar{y}_{n,i}^{r}
    =
    \frac{1}{m_{n,i}}
    \sum_{k=1}^{K}
    \mathbb{I}
    \left[i\in\mathcal S_\theta^{\pi_k^r}(x_n)\right]
    y_{n,i}^{\pi_k^r}.
    \label{eq:app_empirical_correctness}
\end{equation}
This quantity measures the fraction of random-path observations in which the candidate is matched as a TP.

For the Brier score, the inverse-exposure-weighted loss of an individual candidate can be decomposed as
\begin{equation}
\begin{aligned}
&\frac{1}{m_{n,i}}
\sum_{k=1}^{K}
\mathbb{I}
\left[i\in\mathcal S_\theta^{\pi_k^r}(x_n)\right]
\left(s_{n,i}(\vartheta)-y_{n,i}^{\pi_k^r}\right)^2
\\
&=
\left(s_{n,i}(\vartheta)-\bar{y}_{n,i}^{r}\right)^2
+
\bar{y}_{n,i}^{r}(1-\bar{y}_{n,i}^{r}).
\end{aligned}
\label{eq:app_brier_decomposition}
\end{equation}
Since the second term is independent of the confidence score, minimizing this candidate-level loss drives the native confidence toward the empirical correctness rate $\bar{y}_{n,i}^{r}$.

\begin{figure}[!htb]
  \centering
  \includegraphics[width=1.0\linewidth]{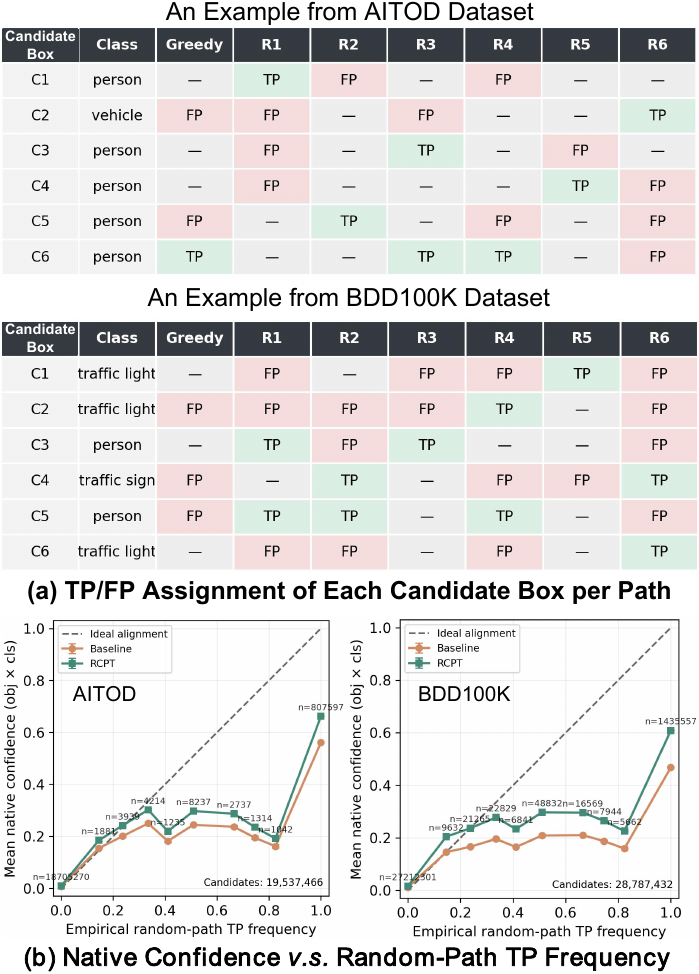}
    
    \caption{
    Multi-path correctness and confidence alignment on AI-TOD~\cite{ai-tod} and BDD100K~\cite{BDD100K} datasets using YOLOv5~\cite{YOLOv5} as the base detector.
    (a) Example showing TP/FP assignments of the same candidate boxes under the greedy path and six independently sampled random paths (R1--R6). A dash indicates an unselected candidate.
    (b) Mean native confidence versus empirical TP frequency across random paths. The dashed line indicates ideal alignment.
    }
    \label{fig:rcpt_mechanism}
    
\end{figure}

More generally, for any proper scoring rule, the corresponding candidate-level loss can be expressed as
\begin{equation}
\begin{aligned}
&\frac{1}{m_{n,i}}
\sum_{k=1}^{K}
\mathbb{I}
\left[i\in\mathcal S_\theta^{\pi_k^r}(x_n)\right]
\ell_{\mathrm{proper}}
\left(s_{n,i}(\vartheta),y_{n,i}^{\pi_k^r}\right)
\\
&=
\bar{y}_{n,i}^{r}
\ell_{\mathrm{proper}}(s_{n,i}(\vartheta),1)
+
(1-\bar{y}_{n,i}^{r})
\ell_{\mathrm{proper}}(s_{n,i}(\vartheta),0),
\end{aligned}
\label{eq:app_general_proper_score}
\end{equation}
which is minimized when $s_{n,i}(\vartheta)=\bar{y}_{n,i}^{r}$.

Furthermore, inverse exposure weighting ensures that each candidate contributes a unit total weight to the random-branch objective:
\begin{equation}
    \frac{1}{m_{n,i}}
    \sum_{k=1}^{K}
    \mathbb{I}
    \left[i\in\mathcal S_\theta^{\pi_k^r}(x_n)\right]
    =1.
\end{equation}
Consequently, frequently selected candidates do not dominate the optimization simply because they appear in more random paths. This candidate-balanced formulation allows RCPT to exploit repeated correctness observations while maintaining balanced contributions across selected candidates. Together, the two branches provide complementary supervision. The greedy branch preserves alignment with actual inference outcomes, while the random branch encourages confidence estimates to capture empirical correctness across alternative detection paths.

\subsection{Empirical Evidence of Multi-Path Supervision}
\label{app:empirical_evidence}

To empirically validate the proposed motivation, we examine multi-path correctness supervision on AI-TOD~\cite{ai-tod} and BDD100K~\cite{BDD100K} using YOLOv5~\cite{YOLOv5} as the base detector. As illustrated in the example of Fig.~\ref{fig:rcpt_mechanism}(a), the same candidate boxes can receive different TP/FP assignments across the greedy path and independently sampled paths, demonstrating that prediction correctness is path-dependent rather than fixed. This phenomenon is also observed at the dataset level. 24,821 and 140,647 candidate boxes selected by at least two random paths exhibit varying TP/FP assignments on AI-TOD~\cite{ai-tod} and BDD100K~\cite{BDD100K}, respectively, providing additional correctness observations beyond the greedy path. 

Furthermore, Fig.~\ref{fig:rcpt_mechanism}(b) shows how native confidence varies with empirical TP frequency across random paths. Specifically, the horizontal axis represents the empirical TP frequency of candidates across the random paths selecting them, while the vertical axis represents their mean native confidence. Each point corresponds to candidates grouped by their empirical TP frequency, with the number of candidates indicated above it. The dashed diagonal represents ideal alignment, where confidence equals empirical TP frequency.  Ideally, candidates that are more consistently matched as TPs should receive higher confidence. Compared with the baseline, RCPT exhibits a closer correspondence to this trend, with confidence estimates moving closer to the ideal alignment. This indicates that RCPT better captures the variations in candidate correctness across detection paths through the additional path-specific supervision.

\section{More Implementation Details}
\label{app:More Implementation Details}

\subsection{Training Configuration}

We perform RCPT for 12 epochs using AdamW with an initial learning rate of $10^{-5}$, zero weight decay, and cosine learning rate decay. For each image, we sample $K=4$ random paths in addition to the greedy path. The sampling temperature $\tau$ is randomly selected from $\{0.5,1.0,2.0\}$ for each random path, with $\epsilon=0.2$ and $\delta=10^{-12}$. The greedy and random branches are weighted by $\lambda_g=0.8$ and $\lambda_r=0.2$, respectively. We use the logarithmic scoring rule as the proper scoring objective. For computational efficiency, the candidate support is limited to 300 candidates per class, with at most 300 selected predictions per path where applicable. Architecture- and dataset-specific configurations follow their standard detection settings. For example, YOLOv5~\cite{YOLOv5} uses input resolutions of $640\times640$ on COCO~\cite{COCO} and $800\times800$ on AI-TOD~\cite{ai-tod}. Data augmentation is disabled during post-training.

\subsection{Evaluation Protocol}
\label{app:evaluation_protocol}

All confidence metrics are computed on predictions produced by the detector's standard inference procedure. For 2D object detection, TP/FP labels are assigned through class-aware one-to-one matching with ground-truth objects at an IoU threshold of 0.5. We use a low confidence threshold of 0.001 where applicable to retain predictions across a broad confidence range. ECE is computed using 10 equal-width bins over $[0,1]$, while AUROC treats TPs and FPs as positive and negative samples, respectively. Macro-ECE and Macro-AUROC are obtained by averaging the corresponding per-class metrics over valid classes, whereas Pooled-ECE and Pooled-AUROC are computed jointly over predictions from all classes. The base and post-trained detectors are evaluated under identical configurations.

\subsection{Architecture Configuration}
RCPT is implemented across four representative detector architectures, covering anchor-based one-stage~\cite{YOLOv5}, anchor-free one-stage~\cite{YOLO26}, anchor-based two-stage~\cite{Faster-rcnn}, and end-to-end detection paradigms~\cite{Deformable_Detr}. Although these architectures differ in candidate representations and prediction mechanisms, the same RCPT formulation is retained. The implementation adaptations mainly concern candidate construction, native confidence extraction, and the selection of trainable parameters.

\subsubsection{Anchor-Based One-Stage Detection}

We use YOLOv5m~\cite{YOLOv5} across all experiments. In YOLOv5~\cite{YOLOv5}, each prediction is associated with an anchor at a specific feature-map location. The detection head jointly predicts bounding box coordinates, objectness, and class probabilities. Following the native confidence formulation, the confidence score is obtained as the product of objectness and class probability. We retain the original anchor-based box decoding and construct candidates from predictions before Non-Maximum Suppression (NMS). The standard confidence-based NMS procedure defines the greedy path, while random paths are sampled from the same candidate set, followed by class-aware NMS. Each path is independently matched against ground-truth objects to obtain its correctness labels. For optimization, we update only the final prediction convolutions of the detection head. Gradients are enabled for the objectness and classification outputs, while the bounding box regression outputs are kept fixed. The backbone, neck, and all other detector parameters remain frozen.

\subsubsection{Anchor-Free One-Stage Detection}

We use YOLO26m~\cite{YOLO26} across all the experiments. YOLO26~\cite{YOLO26} adopts an anchor-free detection head, where bounding boxes are decoded from anchor points and predicted distances. Its native confidence is directly obtained from the sigmoid-activated classification logits, without an objectness branch. We use the one-to-many prediction branch to construct detection candidates and retain its original NMS-based inference procedure for the greedy path. Random paths are sampled from a fixed candidate support, with class-aware NMS applied to obtain alternative detection outcomes. Path-specific TP/FP labels are independently assigned following the same matching procedure as in RCPT. Only the final classification convolutions of the one-to-many detection head are optimized. The one-to-one branch, bounding box regression layers, backbone, and neck remain frozen, preserving the original localization mechanism and inference procedure.

\subsubsection{Anchor-Based Two-Stage Detection}

Faster R-CNN~\cite{Faster-rcnn} generates region proposals through an anchor-based Region Proposal Network (RPN), followed by Region of Interest (RoI) feature extraction and classification. We treat each RoI--class pair as a detection candidate, using its class-specific regressed bounding box and foreground probability from the native RoI classification softmax as its confidence score. The RPN retains its original proposal generation and NMS procedure. Based on the resulting RoI candidates, the greedy path applies confidence-based selection with class-aware NMS, while random paths use sampling followed by the same suppression procedure. Each path is independently matched against ground-truth objects to determine candidate correctness. Only the final classification layer of the RoI head is optimized, while the backbone, feature pyramid network, RPN, RoI feature extractor, and bounding box regression layer remain frozen.

\subsubsection{End-to-End Detection: Deformable DETR}

We adopt Deformable DETR~\cite{Deformable_Detr} for its faster convergence than the original DETR~\cite{DETR}, making large-scale experiments more practical. Each object query predicts a bounding box and class logits, with native confidence obtained through sigmoid activation. We treat each query--class pair as an individual detection candidate, with its bounding box inherited from the corresponding query. The greedy path is constructed by ranking candidates according to their native confidence and selecting the top 100 predictions. Random paths are sampled from the same query--class candidate set according to the confidence-based sampling distribution, with up to 100 candidates per path. Each path is independently matched against ground-truth objects under one-to-one matching, following its candidate order to assign TP/FP labels. For parameter optimization, only the shared classification layer is updated, while the backbone, transformer, query embeddings, and bounding box prediction layers remain frozen. The original inference procedure is retained without modification.

\subsection{Training Cost}
\label{app:training_cost}

We measure the training cost on a single NVIDIA RTX 3090 GPU with a batch size of 16. On COCO~\cite{COCO}, which contains 118,287 training images, RCPT takes approximately 3 hours per epoch with an input resolution of $640\times640$. On AI-TOD~\cite{ai-tod}, with approximately 11,000 training images and an input resolution of $800\times800$, each epoch takes approximately 10 minutes. With 12 post-training epochs, the total training time is approximately 36 hours on COCO and 2 hours on AI-TOD.

\section{More Experimental Results}
\label{app:More Experimental Details}

\subsection{More Comparison Results}

\begin{figure*}[!htb]
  \centering
  \includegraphics[width=1.0\linewidth]{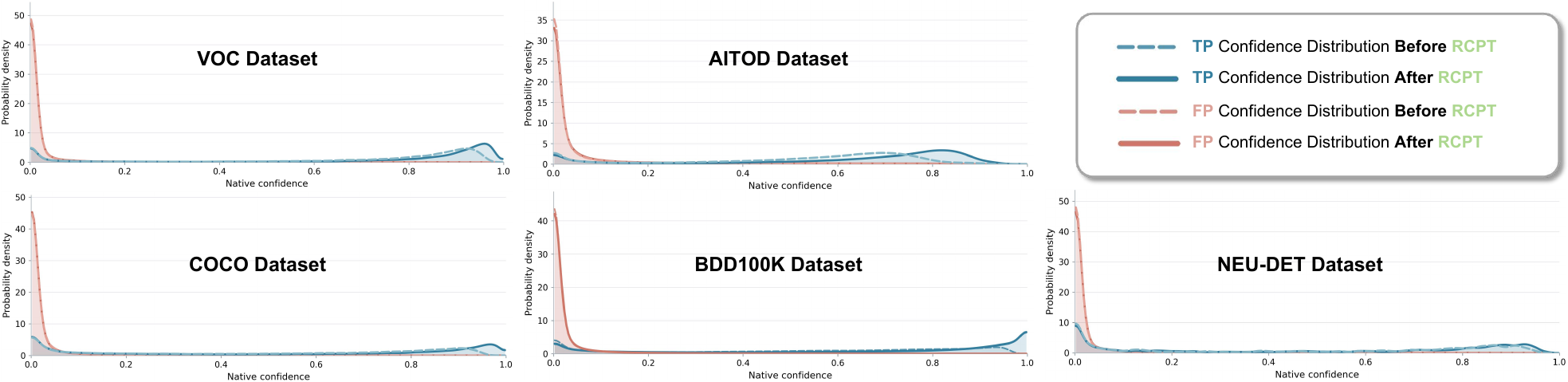}
    
    \caption{
    TP/FP confidence distribution before and after our RCPT on five datasets (COCO\cite{COCO}, VOC~\cite{VOC}, AI-TOD~\cite{ai-tod}, BDD100K~\cite{BDD100K}, and NEU-DET~\cite{NEUDET}) using YOLOv5~\cite{YOLOv5}. 
    }
    \label{fig:tp_fp_distribution}
    
\end{figure*}


\begin{table*}[!htb]
    \centering
    \caption{
    Ablation on hyperparameters on NEU-DET~\cite{NEUDET} using YOLOv5~\cite{YOLOv5}.
    Each experiment varies one hyperparameter while keeping all other
    settings fixed.
    }
    \label{tab:hyperparameter_sensitivity}
    \small
    \setlength{\tabcolsep}{7pt}
    \renewcommand{\arraystretch}{1.2}
    \resizebox{\textwidth}{!}{
    \begin{tabular}{llcccccc}
        \toprule
        \multirow{2}{*}{\textbf{Hyperparameter}}
        & \multirow{2}{*}{\textbf{Setting}}
        & \multicolumn{2}{c}{\textbf{Detection}}
        & \multicolumn{2}{c}{\textbf{Calibration}}
        & \multicolumn{2}{c}{\textbf{TP-FP Discrimination}} \\
        \cmidrule(lr){3-4}
        \cmidrule(lr){5-6}
        \cmidrule(lr){7-8}
        & & \textbf{mAP50}
        & \textbf{mAP50-95}
        & \textbf{Macro-ECE}
        & \textbf{Pooled-ECE}
        & \textbf{Macro-AUROC}
        & \textbf{Pooled-AUROC} \\
        \midrule

        YOLOv5 Baseline & -- 
        & 0.737 & 0.428 & 0.033 & 0.027 & 0.882 & 0.889 \\
        \midrule

        (RCPT) Number of random paths $K$
        & 2 & 0.746 & 0.433 & 0.031 & 0.027 & 0.889 & 0.898 \\
        & 4 (Default) & 0.746 & 0.433 & 0.031 & 0.027 & 0.888 & 0.897 \\
        & 8 & 0.746 & 0.433 & 0.031 & 0.027 & 0.889 & 0.897 \\

        \addlinespace[3pt]
        \midrule

        (RCPT) Exploration rate $\epsilon$
        & 0.0 & 0.746 & 0.433 & 0.032 & 0.027 & 0.889 & 0.898 \\
        & 0.2 (Default) & 0.746 & 0.433 & 0.031 & 0.027 & 0.888 & 0.897 \\
        & 0.4 & 0.746 & 0.432 & 0.031 & 0.027 & 0.889 & 0.897 \\

        \addlinespace[3pt]
        \midrule

        (RCPT) Branch weights $(\lambda_g,\lambda_r)$
        & $(0.5,0.5)$
        & 0.747 & 0.433 & 0.030 & 0.027 & 0.890 & 0.898 \\
        & $(0.8,0.2)$ (Default)
        & 0.746 & 0.433 & 0.031 & 0.027 & 0.888 & 0.897 \\
        & $(0.2,0.8)$
        & 0.745 & 0.432 & 0.030 & 0.027 & 0.889 & 0.897 \\

        \bottomrule
    \end{tabular}}
    \label{tab:ablation_hyperparam}
\end{table*}

Fig.~\ref{fig:tp_fp_distribution} illustrates the TP/FP confidence distributions before and after RCPT across five datasets (COCO\cite{COCO}, VOC~\cite{VOC}, AI-TOD~\cite{ai-tod}, BDD100K~\cite{BDD100K}, and NEU-DET~\cite{NEUDET}) using YOLOv5~\cite{YOLOv5}. The observed changes provide an empirical view of how multi-path correctness supervision influences confidence learning. As motivated earlier, a candidate's correctness can vary across detection paths due to differences in prediction selection and one-to-one matching. By independently assigning correctness labels across paths and optimizing the same native confidence scores, RCPT exposes confidence learning to complementary correctness observations beyond the greedy path alone. The resulting distributions show a consistent shift of TP confidence toward higher values across all five datasets, while FP predictions remain predominantly concentrated in the low-confidence region. This indicates that the additional path-specific supervision enables confidence scores to better reflect prediction correctness, rather than merely increasing confidence indiscriminately. Consequently, RCPT improves TP-FP discrimination under the standard inference procedure, demonstrating the effectiveness and cross-dataset applicability.

\subsection{More Ablation Results}

As shown in Table~\ref{tab:ablation_hyperparam}, RCPT exhibits relatively low sensitivity to hyperparameter variations across all tested configurations. Varying the number of random paths ($K$), exploration rate ($\epsilon$), and branch weights $(\lambda_g,\lambda_r)$ leads to only minor performance fluctuations. Notably, all configurations consistently outperform the YOLOv5~\cite{YOLOv5} baseline in detection performance, macro-level calibration, and TP-FP discrimination, while maintaining comparable pooled calibration performance. These results demonstrate that the effectiveness of RCPT is robust to the choice of hyperparameters and does not depend on a narrowly tuned configuration.

\section{More Discussions}
\paragraph{From Confidence Optimization to Detection Performance.} The improvements in TP-FP discrimination and detection performance are closely connected through the role of native confidence scores in object detection. By optimizing confidence scores against path-specific correctness labels using proper scoring rules, RCPT encourages predictions that are consistently matched as true positives to receive higher confidence, while assigning lower confidence to false positives. This improves the relative ordering of correct and incorrect predictions, leading to better TP-FP discrimination. More importantly, RCPT directly updates native confidence scores in a prediction-dependent manner. Since these scores govern both the global ranking of detections for average precision computation and the confidence-based ordering during suppression and selection, the learned score adjustments can promote true positives over competing false positives. Consequently, improved confidence discrimination can translate into better precision-recall performance and higher mAP.

\section{Limitations}
\label{sec:limitations}

As a confidence-focused post-training framework, RCPT operates on candidates generated by the base detector and retains its original localization mechanism. Consequently, its benefits depend on the quality and coverage of the initial candidate set. While RCPT improves confidence estimation and candidate selection, it does not directly recover missed objects or refine inaccurate bounding boxes. An interesting direction for future work is to explore the joint optimization of confidence estimation and localization quality, further extending the benefits of reliable confidence learning.

\end{document}